\documentclass[10pt,twocolumn,letterpaper]{article}
\usepackage[margin=0.75in,columnsep=0.25in]{geometry}
\usepackage[T1]{fontenc}
\usepackage{newtxtext,newtxmath}
\usepackage{amsmath,graphicx,booktabs,xcolor}
\usepackage[numbers,sort&compress]{natbib}
\usepackage{xurl}
\usepackage[hidelinks]{hyperref}
\usepackage{microtype}
\usepackage[font=small,labelfont=bf]{caption}
\newcommand{\Description}[1]{} 
\newif\ifprobe
\probetrue          

\newif\ifdraftnotes
\draftnotesfalse     

\ifdraftnotes
  \newcommand{\todo}[1]{\textcolor{red!70!black}{\textbf{[TODO: #1]}}}
  \newcommand{\verify}[1]{\textcolor{orange!80!black}{\textbf{[VERIFY: #1]}}}
\else
  \newcommand{\todo}[1]{}
  \newcommand{\verify}[1]{}
\fi

\newcommand{\method}{LION}
\newcommand{\methodlong}{Learning on Imagined Observations for N-agent Ad hoc teamwork}
\newcommand{\poam}{POAM}
\newcommand{\marie}{MARIE}
\newcommand{\naht}{NAHT}
\newcommand{\smac}{SMAC}

\title{\textbf{Learning over Imagined Observations for N-Agent Ad Hoc Teamwork}}
\author{Felipe Procaci Kestelman \and Mateus Levi Fernandes \and Alberto Sardinha}
\makeatletter
\renewcommand{\@author}{Felipe Procaci Kestelman\quad Mateus Levi Fernandes\quad Alberto Sardinha\\[0.5em] \normalsize PUC-Rio}
\makeatother
\hypersetup{pdfauthor={Felipe Procaci Kestelman, Mateus Levi Fernandes, Alberto Sardinha}}
\date{}
\begin{document}
\twocolumn[
\begin{@twocolumnfalse}
\maketitle
\begin{abstract}
N-agent ad hoc teamwork (\naht) requires a controlled subteam of agents to cooperate with uncontrolled teammates whose behaviors are unknown in advance. Existing solutions are model-free and must experience many team compositions directly in the environment, which makes learning sample inefficient. We propose \method{} (\methodlong), which brings model-based reinforcement learning to \naht{}: a multi-agent world model is learned from the controlled agents' own interaction, and the controlled agents' policies are optimized on trajectories imagined with that model. Because the uncontrolled teammates are part of the dynamics the model must predict, teammate behavior is considered even without an explicit agent-modeling module or teammate labels. On the StarCraft Multi-Agent Challenge, \method{} reaches within 400k environment steps the return that the model-free \poam{} baseline attains only after about 13M, needing between 52 and 123 times fewer environment steps across performance levels, and its return is unchanged when deployed with teammates it never trained with. A linear probe of the frozen world model shows that the teammates' type becomes decodable from its latent state within the first steps of an episode, without any teammate label in training. Our results indicate that world models are a practical route to sample-efficient \naht{}.
\end{abstract}
\vspace{1em}
\end{@twocolumnfalse}
]
\section{Introduction}
\label{sec:introduction}

As autonomous agents are increasingly deployed in shared environments, they must be able to cooperate with agents they were not designed or trained with. This is the problem of ad hoc teamwork (AHT) \cite{stone2010ad}: an agent must collaborate with teammates without any pre-coordination -- no joint training, shared conventions or agreed communication protocol -- and so must adapt to them online, during the interaction itself \cite{adhocreview}. Whether by training against a diverse population of teammates \cite{fcp, mep} or by explicitly modelling the teammates it observes \cite{plastic, liam}, AHT methods make a single agent robust to the different skill levels and behaviors it might encounter.

But in real-world collaborative scenarios, an agent will rarely be acting alone: it is more likely that it will be deployed with a team of its own, while still having to deal with unknown teammates. A company that sends several robots into a warehouse shared with other vendors can train its own robots together, but must also consider the fact that their robots will have to deal with those trained by other companies. In this context, it is not a single agent that must be able to adapt itself to other agents, but an entire subteam -- whose members must additionally learn to cooperate among themselves. This extension of the problem, proposed by \citet{nagent}, is called N-agent ad hoc teamwork (NAHT). In NAHT, a learner controls $N$ of the $M$ agents in a team, and $N$ itself can change from one episode to the next; the controlled agents must coordinate with each other, as in cooperative multi-agent reinforcement learning (MARL), while adapting to the $M-N$ uncontrolled teammates, as in AHT.

The reference approach for NAHT is Policy Optimization with Agent Modeling (POAM) \cite{nagent}, proposed together with the problem itself. POAM lets a subteam of controlled agents cooperate with unknown teammates by creating a ``team embedding'' -- which summarizes the behavior of the agent's team -- and using it as additional input to the policy. This way, the single policy trained for all agents can adapt to an unknown group of teammates even if it is conditioned only on each agent's own local observations.

While POAM uses an encoder-decoder architecture to learn the team embedding, the policy itself is trained using a standard model-free algorithm (IPPO) \cite{Witt2020IsIL}. Being model-free, the policy learns what its actions cause only by trying them, so a new batch of transitions from the environment is needed for each improvement step. But from each controlled agent's point of view, its teammates are part of the environment; the only information each agent has about its teammates comes from its own observations. Thus, learning the team embedding in POAM also requires batches of transitions; and since the team composition in NAHT is resampled at every episode, these transitions must cover the whole range of teammate types and team sizes the controlled agents may face, creating an even bigger sample requirement.

Model-based reinforcement learning can be used to address exactly this cost. By using collected transitions to fit a model of the environment's dynamics and rewards, a model-based agent can improve its policy by interacting with imagined trajectories instead of the environment itself, an idea that goes back to Dyna \cite{dyna} and has since been developed extensively \cite{moerland2023survey, worldmodel, dreamer, mbpo}. While interaction with the environment is still necessary to fit the model, each real transition obtained can be reused across many imagined ones, so fewer of them are needed for policy improvement. World models of this kind have reached strong performance with small interaction budgets in single-agent settings \cite{simple, dreamerv3, iris}, and, more recently, in cooperative multi-agent ones \cite{mambpo, mamba, mabl, mazero, marie}.

These two lines of work have not yet met. To our knowledge, every existing NAHT method \cite{nagent, wang2025sequence, wang2025shapley} is model-free; thus, the number of interactions they need to learn grows with the range of team compositions the controlled agents must handle. Existing multi-agent world models, in turn, assume that the learner controls the whole team, so the dynamics they learn are those of the environment and of the learner's own policies, never those of a teammate it did not train. Model-based learning has reached single-agent ad hoc teamwork \cite{teamster}, but with one controlled agent and a separately trained teammate model. To our knowledge, there is no model-based method for NAHT.

Closing this gap does not require modeling the teammates explicitly. Since everything the controlled agents can learn about their unknown teammates reaches them through their own observations, a world model trained to predict those observations has to account for the teammates' influence on them. Such a model would not need to represent the teammates better than the observations already do; it would only need to preserve what they reveal while allowing the controlled agents' policies to be improved on imagined, rather than real, environment interaction. Therefore, if a world model could be trained alongside the controlled agents' policies, the adaptivity that POAM obtains from an explicit agent model would become available at a fraction of its sample cost.

With this goal in mind, we propose \textbf{LION}, or Learning on Imagined Observations for N-agent ad hoc teamwork. LION builds on the MARIE world model \cite{marie} and adapts it to NAHT: the world model, its tokenizer and the shared policy of the controlled agents learn from the controlled agents' observations alone, and the policy is improved on trajectories imagined with the world model. Our contributions are as follows. First, LION is, to our knowledge, the first model-based method for NAHT. Second, on the StarCraft Multi-Agent Challenge (SMAC) \cite{smac}, LION reaches, within only 400k environment steps, the return that POAM attains only after about 13M steps, and across performance levels it needs between 52 and 123 times fewer environment steps. Third, agents trained with LION show no loss of return when paired with teammates they never trained with.\ifprobe{} Fourth, a probing analysis of the frozen world model shows that the teammates' type becomes linearly decodable from its latent state within the first steps of an episode, without any teammate label in training.\fi

\section{Related Work}
\label{sec:relatedwork}

In ad hoc teamwork, a single agent must cooperate with teammates it was not coordinated with in advance \cite{stone2010ad, adhocreview}. Most solutions are based on one of two approaches (or both simultaneously). The first approach makes the agent robust by training it against a diverse population of teammates, so that at deployment the unknown teammate resembles one already seen. The population can be built from self-play checkpoints of different skill levels \cite{fcp}, by rewarding diversity in the teammates' trajectories \cite{trajedi} or in the population as a whole \cite{mep}, or by generating teammates that are incompatible with one another or demand distinct best responses \cite{lipo, brdiv}. The second approach models the teammates explicitly: by maintaining a belief over a library of known teammate types \cite{plastic}, by attending over the teammates' observed behavior \cite{aateam}, by reasoning over the team as a graph that can change size \cite{gpl}, or by learning to reconstruct the teammates' observations and actions from the agent's own local history \cite{liam}. It is in this case that model-based learning has been useful: PLASTIC-Model \cite{plastic} has agents plan with learned teammate models, while TEAMSTER \cite{teamster} learns a model of the environment and a separate model of the teammates, using both to improve the agent's policy. All of these methods, nevertheless, control a single agent, and the model-based ones give the teammates a model of their own, apart from the environment's.

N-agent ad hoc teamwork (NAHT) generalizes the AHT setting to a subteam of $N$ controlled agents that must cooperate with each other as well as uncontrolled teammates. \citet{nagent} show that neither single-agent AHT policies nor cooperative MARL policies are sufficient for this new context. Their method, POAM, trains a policy shared by all controlled agents with independent PPO \cite{Witt2020IsIL}, conditioning it on a team embedding produced by a LIAM-style \cite{liam} encoder-decoder from each controlled agent's local history. Subsequent work kept the model-free learner and changed the policy class; MAT-NAHT \cite{wang2025sequence}, for example, replaced the agent-modeling objective with a centralized transformer over the controlled agents' histories, while the Shapley Machine \cite{wang2025shapley} framed NAHT as a cooperative game and shaped each controlled agent's credit with Shapley values. None of these methods, however, learns a model of the environment.

Past work shows that learning a model of the environment can reduce the sample cost of model-free learning. Dyna \cite{dyna, Sutton1998} first proposed learning a model of the environment and improving the policy on experience imagined with it, and model-based learning has since become the standard answer to the sample inefficiency of model-free methods \cite{moerland2023survey, simple, mbrlguarantees}. Latent dynamics models learned from pixels \cite{worldmodel, planet, dreamer} now solve a wide range of tasks with a fraction of the interaction model-free agents need \cite{dreamerv3}, and transformer world models over discrete tokens achieve the same effect on the Atari 100k benchmark introduced by SimPLe \cite{simple, iris}. Model-based policy optimization \cite{mbpo} makes the trade-off explicit: short imagined rollouts branched from real states keep model error bounded while multiplying the data available to the policy.

Extending world models to cooperative teams has been shown to preserve this sample efficiency in the multi-agent context. MAMBPO \cite{mambpo} applies model-based policy optimization to multi-robot control with a centralized learned model; MAMBA \cite{mamba} gives each agent a world model similar to Dreamer \cite{dreamer} and lets the models communicate; MABL \cite{mabl} learns a bi-level latent model with a global latent used only in training; MAZero \cite{mazero} plans with a centralized learned model through tree search; and MARIE \cite{marie} tokenizes each agent's observations, predicts local dynamics with a per-agent transformer, and aggregates across agents with a centralized Perceiver during training, reporting substantially better sample efficiency than model-free baselines on SMAC. In all of these, the learner controls every agent in the team, so the model only ever has to predict policies the learner itself is training.

Because NAHT sits between ad hoc teamwork and cooperative multi-agent learning, it can borrow from both. Ad hoc teamwork has learned to read unknown teammates off the controlled agent's own observation history, which is what makes its agents robust to whoever they are deployed with. World models, meanwhile, have made multi-agent policies far cheaper to improve by moving most of that improvement into imagination. No existing method for NAHT unites the two: a world model of the controlled agents' experience, with the uncontrolled teammates folded into the dynamics it must predict, used to improve the subteam's policy in imagination. This is the gap LION seeks to fill.

\section{Methodology}
\label{sec:methodology}

Since \method{} places the \marie{} world model \cite{marie} inside the \naht{} training scheme, we evaluate it on three questions that mirror the original setup of \citet{nagent}:
\begin{itemize}
    \item \textbf{RQ1}: Does \method{} reach the return of \poam{} with fewer environment steps?
    \item \textbf{RQ2}: Does the policy learned by \method{} keep its return against teammates it never trained with?
    \ifprobe{}
    \item \textbf{RQ3}: Does the world model learned through \method{} retain information about the teammates it was never asked to model?
    \fi
\end{itemize}

Section~\ref{sec:background} defines the problem and the two methods \method{} is built from; Section~\ref{sec:method} describes what \method{} changes and why; finally, Section~\ref{sec:setup} presents the protocol used to answer these questions.

\subsection{Background}
\label{sec:background}

\subsubsection{N-agent ad hoc teamwork}

Following \citet{nagent}, the task is a finite-horizon decentralized partially observable Markov decision process with $M$ agents, in which agent $i$ receives a local observation $o_i^t$, selects an action $a_i^t$ from its own action set, and all agents receive a shared reward $r_t$; $\gamma$ is the discount factor and $T$ the episode horizon. Each agent acts on its local history of observations and actions, $h_i^t = (o_i^1, a_i^1, \ldots, o_i^t)$. In \naht{}, $N$ of the $M$ agents are controlled by the learner and the remaining $M-N$ are uncontrolled: they execute fixed, pre-existing policies that the learner does not train, and whose behavior the controlled agents see only through their own observations at execution. We define $\mathcal{C}$ and $\mathcal{U}$ as the sets of controlled and uncontrolled agent indices in an episode. At the start of every episode a team-sampling procedure $X$ draws $N$, the controlled agents' slots and the uncontrolled policies, so that both the number and the behavior of the teammates change between episodes. The controlled agents share a policy $\pi_\theta$ conditioned on local history only, and the objective is the expected return under team sampling,
\begin{equation}
\label{eq:naht_objective}
J(\theta) = \mathbb{E}_{(\mathcal{C},\,\mathcal{U}) \sim X}\; \mathbb{E}_{\pi_\theta,\, \mathcal{U}} \left[ \sum_{t=0}^{T-1} \gamma^t r_t \right].
\end{equation}
When $N=1$, \naht{} reduces to ad hoc teamwork, and when $N=M$, to cooperative MARL; \citet{nagent} show that methods designed for either extreme fall short in between.

\subsubsection{\poam{}}
Policy Optimization with Agent Modeling \cite{nagent} is the reference method for \naht{} and our baseline. It trains the shared policy with independent PPO \cite{Witt2020IsIL}, which sidesteps the varying number of controlled agents, and conditions the actor and the critic on a team embedding. The embedding is produced by an encoder from each controlled agent's own local history and is trained, in the manner of LIAM \cite{liam}, by decoders that reconstruct the current observations and actions of all other agents in the team. The other agents' streams serve only as reconstruction targets during training, so execution needs nothing beyond local history. Every component, the policy as much as the agent model, is fit on transitions collected in the environment.

\subsubsection{\marie{}}
Multi-Agent auto-Regressive Imagination for Efficient learning (\marie{}) \cite{marie} is a multi-agent world model for cooperative MARL, built from three components: (1) a vector-quantized autoencoder \cite{vqvae} which tokenizes each agent's local observation into $K$ discrete tokens from a shared codebook; (2) a causal transformer \cite{attentions}, with parameters shared across agents, which models each agent's sequence of observation tokens and actions and predicts the next observation tokens, the reward, the episode termination and, on \smac{}, the available-action mask; (3) a Perceiver \cite{perceiver} that cross-attends over the tokens of all agents at the same timestep and writes one aggregated feature back into each agent's sequence. This aggregation is what makes \marie{} a \textit{centralized-training, decentralized-execution} (CTDE) method: the per-agent models exchange information while the world model is fit, but the policy, a PPO-style actor-critic with parameter sharing trained exclusively on imagined trajectories, receives only the tokenizer's reconstruction of the agent's own observation, so neither the transformer nor the Perceiver is needed at execution. On \smac{}, \marie{} reports higher win rates than model-free and model-based baselines within budgets of 100k to 400k environment steps.

\subsection{\method{}: \methodlong}
\label{sec:method}

\method{} follows the \naht{} training scheme of Section~\ref{sec:background}: the team is resampled at every episode, and the controlled agents act with a shared policy from local information only. What \method{} changes is how that policy is trained: instead of \poam's model-free learner, the controlled agents' experience is used to fit a \marie{} world model, and the policy is improved on trajectories imagined with it. Porting \marie{} from a fully controlled team to a mixed one requires the changes described below: the world model must see only the controlled agents' streams, and must therefore learn the teammates' influence implicitly; and its training batches must follow a team composition that changes between episodes.

\paragraph{Learning exclusively from the controlled agents' experience.}
In \marie{}, the Perceiver aggregates over every agent in the team, while in \method{}, it aggregates over the controlled subteam alone. Writing $\mathbf{x}_{j,t}$ for agent $j$'s observation tokens at time $t$ and $a_j^t$ for its action, the aggregated feature $e_{i,t}$ that the Perceiver $F_\phi$ writes back into controlled agent $i$'s sequence is
\begin{equation}
\label{eq:perceiver}
e_{i,t} = F_\phi\big(\{(\mathbf{x}_{j,t}, a_j^t) : j \in \mathcal{C}\}\big)_i ,
\end{equation}
whereas \marie{} would take $j \in \{1,\ldots,M\}$.

Every episode is stored in full, but before a batch reaches the tokenizer, the world model or the policy, it is compacted to the controlled slots: their observations, actions and available actions, the shared reward and the termination flag. The global state, the uncontrolled agents' observations and actions, and the identity of the teammate type are discarded, and no teammate label is used anywhere. The controlled agents' policy acts on local information, so the trajectories it is trained on in imagination should contain exactly what it will see at execution. Giving the model the uncontrolled streams as inputs would also require imagining them, which amounts to the separate teammate model of TEAMSTER \cite{teamster} that \method{} is designed to avoid. Sharing information within the controlled subteam during training, on the other hand, is the standard CTDE assumption: the learner's own agents can pool what they know while they are trained, whereas the uncontrolled agents are, by the definition of the problem, outside its reach.

\paragraph{A variable number of controlled agents.}
Because $N$ changes between episodes, replay sampling and agent grouping are modified so that the shared model and policy parameters never see a mixed group. Each minibatch contains a common controlled-agent count $N$, with world-model sequences additionally grouped by controlled-slot assignment to preserve stream identity; for a batch containing $N$ controlled agents, training temporarily adopts $N$ as its group size. The Perceiver receives the $N$ agents' observation tokens and action embeddings and uses the first $N$ of its learned slot queries to produce one aggregated feature per controlled stream, so Equation~\ref{eq:perceiver} holds for any $N$. Critic evaluation and imagined PPO updates preserve these subteam groupings, and $N$ remains fixed throughout each imagined rollout.

\paragraph{What the world model learns.}
The uncontrolled teammates reach the world model through one channel only: the controlled agents' observations, which on \smac{} include the position and health of visible allies, and the rewards those agents receive. The output the model must predict is $y_t = (\mathbf{o}_{\mathcal{C},t+1}, r_t, d_t)$, where $d_t$ is the termination flag. Let $H_{\mathcal{C},t}$ be the controlled agents' joint history, $H_t$ the full joint history that includes the uncontrolled agents' streams, and $\mu_{\mathcal{U}}$ the uncontrolled policies sampled by $X$. The distribution the model is fit to is then written as
\begin{equation}
\label{eq:effective_dynamics}
\begin{split}
p(y_t \mid H_{\mathcal{C},t}, \mathbf{a}_{\mathcal{C},t})
= \mathbb{E}_{X}\;
&\mathbb{E}_{H_t \mid H_{\mathcal{C},t},\, X}\;
\mathbb{E}_{\mathbf{a}_{\mathcal{U},t} \sim \mu_{\mathcal{U}}(\cdot \mid H_t,\, X)} \\
&\big[\, p(y_t \mid H_t, \mathbf{a}_{\mathcal{C},t}, \mathbf{a}_{\mathcal{U},t}) \,\big].
\end{split}
\end{equation}

From the above equation, it follows that the model predicts the next controlled observations and the reward only after marginalizing the teammates' actions, the part of the history it cannot see, and the team composition itself. This means it has to learn, implicitly, how the teammates behave: otherwise it cannot predict what the controlled agents will see. Since the world model is conditioned on the controlled history rather than on the team composition, a teammate type is identified from its effect on the observations -- which is the implicit modeling Section~\ref{sec:introduction} describes and the reason a new teammate (RQ2) is a genuine test rather than a lookup\ifprobe{}. Whether this implicit modeling leaves a recoverable trace in the model's latent state is the question of RQ3\fi.

Another consequence of Equation~\ref{eq:effective_dynamics} is that an imagined rollout samples from this marginal at every step: nothing holds a sampled teammate identity fixed across imagined steps, so the longer the rollout the more it averages over the pool. \method{} keeps rollouts short for this reason as much as for the usual compounding of model error \cite{mbpo}.

\paragraph{Architecture and training.}
The tokenizer, the transformer and its prediction heads, including the continuation head, are those of \marie{}, with the sizes and losses of Table~\ref{tab:hparams}; the only change is that each transformer block carries the aggregated feature of Equation~\ref{eq:perceiver}, so the model is conditioned on the controlled subteam alone. Training follows \marie{}'s schedule, in update events of 100 new real transitions: the tokenizer and the world model each take 200 gradient steps, and the policy then runs 5 imagination rounds, each rolling 600 contexts drawn from the controlled agents' replay for 15 steps in the world model and updating the actor and critic by PPO on the result. Every 100 real transitions therefore yield $5 \times 600 = 3000$ imagined 15-step rollouts, or 45{,}000 imagined transitions. This is the mechanism by which \method{} needs fewer real ones: the real transitions serve to keep the model, not the policy, up to date. The actor acts on the last 5 tokenizer-reconstructed frames of the agent's own observation, and the critic adds an attention layer over the reconstructed observations of the controlled agents, which plays the role of the centralized state that the world model cannot produce. At execution only the frozen tokenizer and the actor are used, so \method{} has no access to information that \poam{} lacks at deployment; its advantage lies in how the training data is used.

\begin{table}[t]
  \caption{\method{} hyperparameters. Values follow the \marie{} configuration for \smac{} 3s\_vs\_5z.}
  \label{tab:hparams}
  \small
  \begin{tabular}{@{}lp{0.70\columnwidth}@{}}
    \toprule
    Tokenizer & $K=16$ tokens; codebook $512 \times 128$; EMA decay 0.8; commitment weight 10; AdamW, lr $3\times10^{-4}$; batches of 256 frames \\
    World model & 10 layers, 4 heads, width 256, feed-forward 1024; context 15 steps; AdamW, lr $10^{-4}$; batches of 30 sequences \\
    Perceiver & 2 layers, 8 heads \\
    Imagination & horizon 15; 5 rounds of 600 contexts per event; 5-frame starting context \\
    Actor--critic & 2 hidden layers; 8-head critic attention; Adam, lr $5\times10^{-4}$; PPO with 5 epochs, clip 0.2, $\lambda=0.95$, entropy coefficient $10^{-3}$ \\
    Schedule & event every 100 real transitions after a prefill of 1000; 200 tokenizer and 200 world-model steps per event; world model from event 10, policy from event 20 \\
    \bottomrule
  \end{tabular}
\end{table}

\subsection{Experimental Setup}
\label{sec:setup}

We evaluate \method{} on the \texttt{3s\_vs\_5z} map of the StarCraft Multi-Agent Challenge (\smac{}) \cite{smac}, where $M=3$ allied Stalkers face five enemy Zealots, with an episode limit of 250 steps. \smac{} is an established benchmark for cooperative MARL and was used in the original \naht{} study to evaluate \poam{} \cite{nagent}. Its partial observability is a challenge for world-model learning, since local observations may not carry enough information to predict subsequent observations and rewards. \smac{} has a known limitation of limited variation in initial conditions, which allows open-loop policies to perform well on some maps \cite{smacv2}; the \naht{} scheme adds variation of its own, since the team is resampled at every episode. We focus on a single map because of the computational cost of world-model training (Section~\ref{sec:limitations}).

For the uncontrolled teammate pool, we use the one made available by \citet{nagent}, consisting of teams trained in self-play with IPPO \cite{Witt2020IsIL}, MAPPO \cite{ippo}, QMIX \cite{qmix}, VDN \cite{vdn} and IQL \cite{iql}. At every episode reset the number of uncontrolled agents is drawn uniformly from $\{1, 2\}$, so \method{} controls one or two of the three units, and a teammate type is drawn uniformly from the five.

\paragraph{Baselines.}
We compare against \poam{} using the original configuration of \citet{nagent}: 8 parallel environments, 5 PPO epochs, a clipping parameter of 0.1, a learning rate of $5\times10^{-4}$, and 64-dimensional encoder and team embedding representations. The baseline is trained for 20 million environment steps across five seeds. We compare learning curves and the number of real-environment steps required to reach shared performance thresholds. This comparison assesses interaction efficiency under each method's training configuration; it does not control for the number of gradient updates or computational cost.

\paragraph{Training and evaluation protocol.}
\method{} is trained with 4 parallel environments for 400k steps and evaluated with stochastic action selection on 128 test episodes every 20k steps; \poam{} is evaluated greedily on 128 test episodes every 50k steps. Learning curves are plotted against the cumulative number of real training environment steps, counting each joint transition once regardless of the controlled-subteam size; imagined transitions and evaluation episodes are excluded from this count, and evaluation episodes never enter the replay. For both \method{} and the standard \poam{} baseline, individual curves are linearly interpolated onto a common timestep grid within the range supported by all five runs, without extrapolation. Shaded bands show pointwise 95\% Student-$t$ confidence intervals for the mean, $\bar{R}(t)\pm t_{0.975}sd(t)/\sqrt{5}$, where $sd(t)$ is the sample standard deviation across runs. Code and configurations will be released upon acceptance.

\paragraph{Generalization to unseen teammates (RQ2).}
Following Section 6.3 of \citet{nagent}, we evaluate the trained \method{} policy against teammates it never trained with: teams of the same five algorithms trained from a different random seed (112358), which \citet{nagent} show to follow incompatible coordination conventions. We collect 25 episodes per teammate type and per number of uncontrolled agents (250 episodes in total) for each of the two seeds and compare mean test return with 95\% confidence intervals.

\ifprobe
\paragraph{Probing for teammate information (RQ3).}
\label{sec:probe_setup}
To test whether the world model encodes the teammates' behavior, we freeze the trained model and fit linear probes to predict the teammate type (5 classes, chance $0.2$) from several representations of a controlled agent's history of length $t$: the world model's aggregated hidden state after the most recent 15-step window (\emph{wm}, 256-d); the same readout from a randomly initialized world model (\emph{wm-rand}), which controls for information the architecture mixes in without training; the raw observation stack over the last 5 and 15 frames (\emph{raw5}, \emph{raw15}); and the tokenizer-reconstructed 5-frame stack that the actor actually receives (\emph{recon5}). The probe is a multinomial logistic regression with $L_2$ regularization on standardized inputs, evaluated by 5-fold cross-validation grouped by episode so that no episode contributes to both training and test folds. We use the 250 in-distribution episodes of RQ2, which yields 375 samples per $t$ (one per controlled agent), and report accuracy against $t$ separately for one and two uncontrolled teammates. The comparison of interest is \emph{wm} against \emph{raw15}, which covers the same temporal window: it asks whether the latent carries teammate information beyond the observations it was computed from. Since the linear probes could be limited by their capacity, we also fit a two-layer MLP probe (512 and 256 hidden units) to \emph{wm} and \emph{raw15} under the same protocol.
\fi

\section{Results}

We evaluate \method{} against standard \poam{} on the \smac{} map 3s\_vs\_5z under the protocol of Section~\ref{sec:setup}, with five runs per method. \method{} achieves results comparable to \poam's in a small fraction of the latter's interactions, and the policy it learns transfers to unseen teammates without relevant loss.\ifprobe{} The world model, trained with no teammate label, also keeps the teammates' behavior in its latent state.\fi

\subsection{RQ1: Sample Efficiency}

\begin{figure*}[t]
  \centering
  \includegraphics[width=\textwidth]{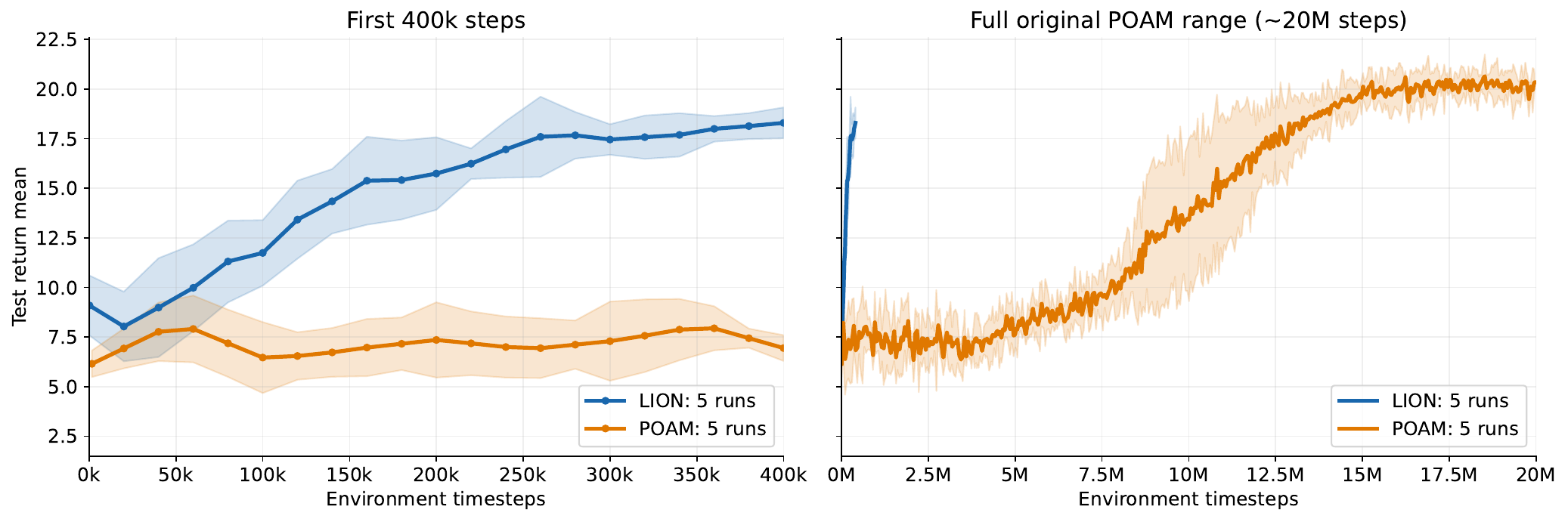}
  \caption{Mean test return against environment steps on 3s\_vs\_5z, five runs per method, with pointwise 95\% confidence bands. Left: \method's full 400k-step budget. Right: \poam's full 20M-step budget, with the same \method{} curve at the left edge. \method{} runs vary the teammate-population seed with the training seed fixed; \poam{} runs vary the training seed. \method{} reaches a return of about 18 within 400k steps, a level \poam's mean curve reaches only after about 13M.}
  \Description{Two line plots compare LION and POAM on the 3s versus 5z task. Both show mean test return against real training environment steps, with shaded confidence bands. The left panel covers zero to 400,000 steps: LION rises from about 9 to about 18, while POAM remains around 6 to 8. The right panel extends to 20 million steps: POAM gradually reaches a return of about 20, while LION's shorter curve is concentrated near the left edge.}
  \label{fig:main_results}
\end{figure*}

\begin{figure}[t]
    \centering
    \includegraphics[width=\columnwidth]{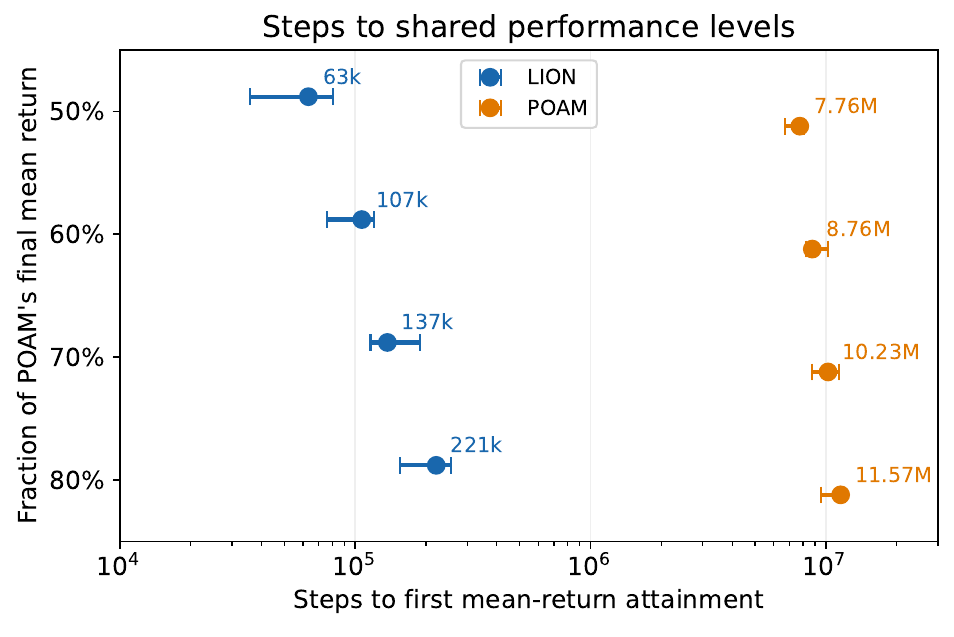}
    \caption{Environment steps at which the mean test return across five runs first reaches 50\%, 60\%, 70\%, or 80\% of \poam's final mean return (20.33), on a logarithmic axis. Error bars are 95\% percentile bootstrap confidence intervals over 50{,}000 whole-run resamples, with the \poam{} reference return held fixed. \method{} reaches every level with between 52 and 123 times fewer environment steps than \poam{}.}
    \Description{A horizontal point-and-error-bar plot compares the real training environment steps needed by LION and POAM to reach four fractions of POAM's final mean return. The horizontal axis is logarithmic. For the 50, 60, 70, and 80 percent levels, LION requires approximately 63,000, 107,000, 137,000, and 221,000 steps, respectively. POAM requires approximately 7.76, 8.76, 10.23, and 11.57 million steps. Horizontal error bars indicate 95 percent bootstrap confidence intervals. LION reaches every displayed level with substantially fewer real steps.}
    \label{fig:thresholds}
\end{figure}

By using a world model, \method{} is able to train the controlled agents' policy before \poam{} even starts learning. Both methods begin at a return of 6 to 9, which a randomly initialized policy earns on 3s\_vs\_5z by surviving part of the episode. \poam{} remains at that level for its first 5M steps, improves between roughly 7M and 15M, and plateaus near a return of 20. \method{} improves steadily from its first 50k steps on: it is above 15 by 160k and ends its 400k-step budget at about 18.3, with the five seeds within about two return points of each other. Figure~\ref{fig:main_results} shows the two learning curves, on \method's budget (left) and on \poam's (right); on the right panel \method's entire run fits in a sliver at the left edge of the axis, before \poam's curve has moved. Returns on this map are dominated by the shaped reward for damage dealt and units kept alive; at these budgets both methods win few episodes, and we compare returns throughout.

How large the gain is depends on the performance level at which it is measured, so we report it as a ratio at matched performance rather than as a single number. For a fraction $\tau$ of \poam's final mean return, we define $B_\tau$ as the number of environment steps at which a method's mean test return over seeds first reaches that level; the sample-efficiency ratio at $\tau$ is
\begin{equation}
  \mathrm{SER}_\tau = B_\tau^{\mathrm{\poam}} \big/ B_\tau^{\mathrm{\method}}.
  \label{eq:ser}
\end{equation}
\method{} reaches half of \poam's final return after 63k steps, \poam{} after 7.76M, a ratio of 123; it reaches the 80\% level after 221k steps, \poam{} after 11.57M, a ratio of 52. The intermediate levels fall between these values (Figure~\ref{fig:thresholds}), so the advantage holds across performance levels rather than at one selected threshold. The ratio decreases with the level because \method's curve flattens over its last 150k steps while \poam's is still rising. \method's final return of about 18.3 is about 90\% of \poam's final return, a level that \poam's mean curve reaches only after 13.26M steps; we do not report it as a threshold because \method{} attains it only at its last evaluation, up to rounding, and in three of four bootstrap resamples. These results support an advantage in sample efficiency rather than a claim of superior asymptotic performance (Section~\ref{sec:limitations}).

Figure~\ref{fig:thresholds} records first attainment, which does not by itself imply that the return stays above the level; the curves in Figure~\ref{fig:main_results} show that it does for \method{} up to the 80\% level. The two methods also differ in evaluation protocol and in the number of policy updates per environment step; both differences are discussed in Section~\ref{sec:limitations}.

\subsection{RQ2: Generalization to Unseen Teammates}

\begin{figure*}[t]
  \centering
  \includegraphics[width=\textwidth]{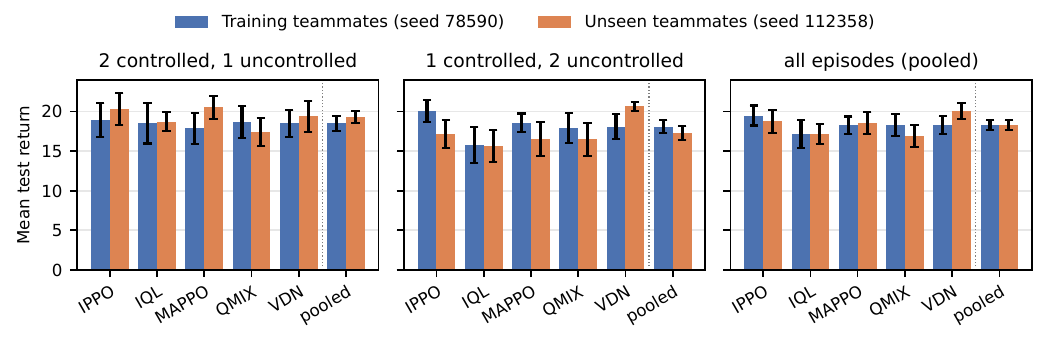}
  \caption{Mean test return of \method{} per teammate type against the teammates used in training (seed 78590) and against unseen teammates of the same algorithms trained from a different seed (112358), with one and two uncontrolled teammates and pooled. Error bars are 95\% confidence intervals (25 episodes per bar, 50 in the pooled panel; the pooled bars at the right of each panel average over the five types). \method's return against unseen teammates is unchanged, and no teammate type shows a consistent decrease.}
  \Description{Comparison of LION's mean test return with training teammates from seed 78590 and unseen teammates from seed 112358. Results are grouped by teammate algorithm: IPPO, QMIX, VDN, MAPPO, and IQL. Separate panels show performance with one uncontrolled teammate, two uncontrolled teammates, and the pooled results. Error bars indicate 95 percent confidence intervals based on 25 episodes per condition and 50 episodes for each pooled estimate.}
  \label{fig:ood}
\end{figure*}

\citet{nagent} report that both \poam{} and IPPO trained in the \naht{} scheme lose return when deployed with teammates trained from a different seed, because such teams follow coordination conventions that differ from those seen in training. Figure~\ref{fig:ood} repeats this test for \method{}. Its pooled return is unchanged: $18.31 \pm 0.60$ against the training-seed teammates and $18.30 \pm 0.59$ against the unseen-seed teammates (win rate 0.09 against 0.08). No teammate type shows a consistent degradation. The per-type differences range from $-1.3$ (QMIX) to $+1.8$ (VDN), and the three cells whose difference exceeds two standard errors go in both directions, which is consistent with chance over fifteen comparisons. We note two caveats: this policy is at 400k environment steps, far from the 20M-step budget at which \citet{nagent} measure the drop, and its returns are dominated by survival behavior that may be largely independent of the teammates' conventions. The probe in RQ3 shows that the teammates are nevertheless distinguishable from the controlled agents' observations, so the invariance is not for lack of teammate signal. A \poam{} checkpoint for the same budget and teammate seed would make this comparison direct; we leave this to future work.

\ifprobe
\subsection{RQ3: Implicit Teammate Modeling}

\begin{figure}[t]
  \centering
  \includegraphics[width=\columnwidth]{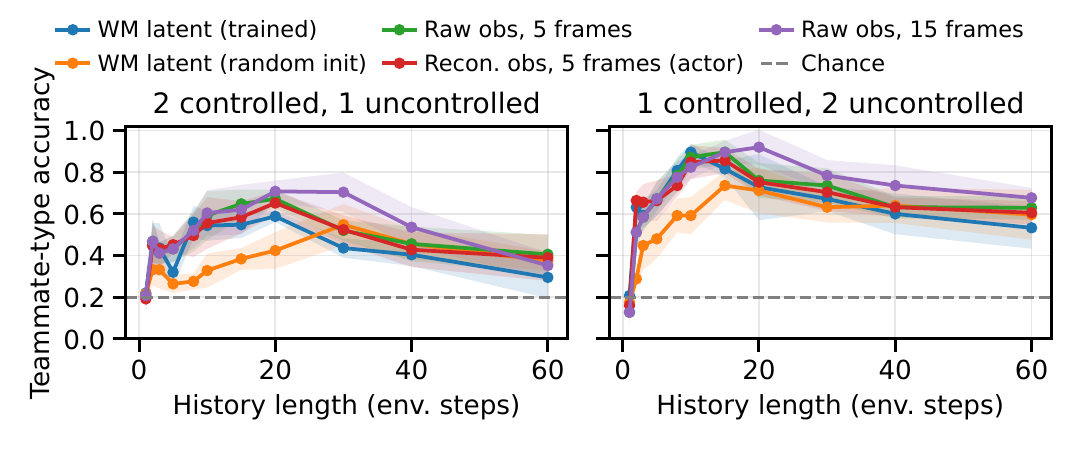}
  \caption{Teammate-type probe accuracy against history length on 3s\_vs\_5z, with two (left) and one (right) controlled agents, for logistic-regression probes on the five representations of Section~\ref{sec:setup}. Shading is the standard deviation across folds; the dashed line is chance (0.2). The teammates' type becomes decodable from the trained latent within 10 to 15 steps, well above the randomly initialized model, but the raw 15-frame observations remain more decodable than the latent.}
  \Description{Two panels show logistic-regression accuracy for predicting teammate algorithm type as a function of history length on the 3s versus 5z task. The left panel uses two controlled agents; the right uses one. Each panel compares four representations: trained world-model latents, randomly initialized world-model latents, raw observation stacks, and tokenizer-reconstructed observations used by the actor. Shaded regions indicate standard deviation across folds. A dashed horizontal line marks chance accuracy of 20 percent for the five teammate types.}
  \label{fig:probe}
\end{figure}

\citet{nagent} also verify \poam's agent-modeling module by measuring, within an episode, how well its decoder predicts the teammates' observations and actions as more of the episode is observed. \method{} has no such module, so we ask the analogous question of its world model directly: is the type of the uncontrolled teammates linearly decodable from the model's latent state, and how does this change with the length of the observed history? Since the world model is trained to reconstruct and predict the controlled agents' observations with no teammate target, the answer is not given in advance. The teammates' type is a slow variable, constant within an episode, and a model can predict the next position and health of a visible ally from its current ones without retaining which algorithm controls it. Whether the dynamics objective keeps this variable in the latent state, and whether it makes it easier to read out than the raw observations do, are therefore empirical questions we explore. Figure~\ref{fig:probe} reports probe accuracy against history length for the five representations of Section~\ref{sec:probe_setup}.

As in \poam{}, teammate information accumulates over the first steps of an episode. Probe accuracy on the trained latent rises from chance to about three times chance within 10 to 15 steps (0.64 pooled at $t=15$; 0.82 to 0.90 when a single controlled agent faces two teammates), and stays clearly above the randomly initialized model at the same $t$ (0.52 at $t=15$, and 0.36 against 0.66 under strong regularization). The random-initialization control is what separates learning from architecture: the Perceiver mixes the controlled agents' streams whether trained or not, and only the trained model places teammate information in the latent well above that baseline. Dynamics prediction alone, with no teammate labels and no access to the uncontrolled agents' streams, is therefore enough to retain it. The probe's errors cluster by algorithm family, confusing IPPO with MAPPO and IQL with VDN, which suggests that what is retained is behavior rather than an arbitrary identifier.

The latent does not, however, carry more than the observations it compresses. A latent computed from an observation window cannot hold more information about the teammates than that window, but it could make the information easier to read out linearly, which is what a learned representation is expected to do. It does not: the 15-frame raw observation stack, which covers the same window, is 7 to 10 points more accurate at every $t \geq 10$ (0.71 to 0.75 against 0.62 to 0.64 pooled), and even the 5-frame stack matches or exceeds the latent. In an additional experiment, we find that the gap is not an artifact of probe capacity: a two-layer MLP probe does not improve on the linear one for either representation (0.72 against 0.74 on the raw stack and 0.64 against 0.63 on the latent at $t=15$), so the linear probe on the observations already sits at the ceiling for this data size. The actor's actual input (the reconstructed 5-frame stack) tracks the raw observations within 3 to 5 points, so the tokenizer preserves nearly all teammate-relevant content of the observation. The ordering of the representations is stable across three orders of magnitude of probe regularization; only the random-initialization control is sensitive to it. Decodability peaks between $t=10$ and $t=30$ and decays later in the episode for every representation, including the raw observations: as units are lost and the fight settles into kiting, the observations stop distinguishing the teammates -- which represents a property of the task, not of the model.

We read these numbers, from one checkpoint and linear probes fit on a few hundred samples per history length, as a diagnostic of what the model learned rather than as a performance claim (Section~\ref{sec:limitations}). From these results, we can conclude that the model retains the teammates' behavior from dynamics prediction alone, and the tokenizer passes nearly all of it to the actor. And since the latent is no richer than the observations, the sample-efficiency gain of RQ1 comes from learning in imagination, not from a better teammate representation.
\fi

\section{Conclusion}

This work demonstrates that learning through imagination can substantially improve the sample efficiency of N-agent ad hoc teamwork. \method{} adapts the \marie{} world model to the \naht{} training scheme, learning predictive dynamics from the controlled agents' streams and optimizing a shared policy on imagined rollouts. This enables a controlled subteam to reuse collected experience while learning to cooperate with teammates whose policies remain outside its control.

On the 3s\_vs\_5z scenario of \smac{}, \method{} achieves in 400k environment steps a mean return that the original \poam{} configuration reaches only after about 13 million, and at lower shared performance levels the reduction in required interactions exceeds a factor of 100. Evaluation with teammates trained under a different seed further shows that the learned policy transfers beyond the teammate checkpoints encountered during training.

Our central finding is that these gains are obtained without explicitly predicting the uncontrolled teammates' actions or providing their identities to the world model. Their effects are instead captured through the controlled agents' observation histories and the predictive dynamics learned from them.
\ifprobe
A linear probe of the frozen model confirms that this predictive learning retains behaviorally relevant teammate information without any supervision for teammate identification, and that the tokenizer preserves it in the actor's input. Since the latent carries no more of this information than the observations themselves, \method's gain comes from learning in imagination rather than from a richer teammate representation.
\fi
These results support controlled-subteam world modeling as a promising approach to learning cooperative behavior under partial team control.

\subsection{Limitations}
\label{sec:limitations}

\method{}'s gains are in sample efficiency, not in compute: on a single RTX 3090 GPU, a \method{} run of 400k steps took about 12 hours and a \poam{} run of 20M steps about 24 hours, roughly 25 times more compute per environment step, spent on world-model updates and imagined rollouts. In wall-clock terms the two are comparable, since \poam{} reaches \method's final return after about 13M steps, or roughly 16 hours at the same throughput; the trade is favorable where environment interaction is the scarce resource and may not be relevant when simulation is cheap. In our experiments, we did not control for update frequency: \method{} performs about 0.77 actor updates per environment step, far more than \poam's default configuration, and a preliminary \poam{} run at the same ratio did not close the gap over 500k steps (single seed, not shown); a full comparison is future work. The comparison is also at a fixed budget of 400k steps: we do not show that \method{} reaches \poam's final return or surpasses it asymptotically, since our runs stop long before \poam's 20M-step budget, and \method{} is evaluated by sampling from its policy whereas \poam{} is evaluated greedily.

The evidence we obtained is also from a single map, 3s\_vs\_5z; the other \smac{} maps of \citet{nagent} and their predator-prey task in the Multi-Particle Environment remain to be run. A preliminary attempt on predator-prey did not learn, and we hypothesize that its nearly sparse collision reward is the cause, since the world model's reward head collapses toward zero and reward sparsity is a known weakness of world models. The generalization and probing analyses use a single checkpoint of a single seed, at a budget where the policy's return may owe more to survival than to coordination with the teammates and far below the budget at which \citet{nagent} measure the loss against unseen teammates. Finally, like \marie{}, \method{} treats episodes cut by the time limit as terminal, a known source of bias in value estimation \cite{pardo2018}; a separate truncation flag with bootstrapping at the limit is a small change we leave for future work.

\subsection{Future Work}

To further explore the potential of world models for N-agent ad hoc teamwork, the natural next benchmark is SMACv2 \cite{smacv2}. Its randomized unit types and start positions remove the fixed initial conditions under which an open-loop policy can succeed on \smac{}, so the policy has to act on what it observes and the world model has to predict a much wider range of situations from the first step of an episode. For \naht{} this variation compounds with the resampling of the team: the same teammate type behaves differently depending on the units and positions it is given, so the model cannot tie a teammate to a fixed opening and must read its behavior from the observations as the episode unfolds. SMACv2 therefore tests exactly the implicit modeling on which \method{} rests, and whether its sample efficiency holds when the environment, not only the team, changes between episodes.

The world model itself could also play a larger role at execution. In \method{} the actor acts on the tokenizer's reconstruction of its own last five observations, so the model is a training-time device: its latent state, which summarizes the whole context window and the model's prediction of what the controlled agents will see and earn next, never reaches the policy. Conditioning the actor on that state, as single-agent world-model agents do \cite{dreamer}, would let the policy act on the model's reading of the teammates and of the near future, at the cost of carrying the model to execution\ifprobe{}; the probes of RQ3 then give a direct way to measure what that reading adds to the actor's five frames\fi.

Conversely, the uncontrolled agents' observations and actions, which \method{} discards, are available during training in the \naht{} scheme, and \poam{} uses them as reconstruction targets. A teammate-prediction head trained on them as an auxiliary loss would give the world model the supervision that \poam's agent model receives, without requiring the uncontrolled streams in imagination or at execution. It is the direct test of whether explicit supervision adds anything to what dynamics prediction already retains about the teammates and, if it does, of whether that addition reaches the policy through imagination.

Finally, the $N-k$ protocol of \citet{nagent}, which evaluates with numbers of controlled agents never seen in training, is of particular interest for \method{}. The Perceiver's slot queries define the aggregation of Equation~\ref{eq:perceiver} for any $N$, but the model and the policy are only ever trained on the subteam sizes the team-sampling procedure produces, so this protocol would show whether \method{} generalizes over the size of its subteam as it does over its teammates (RQ2).

\bibliographystyle{plainnat}
\bibliography{references}
\end{document}